\documentclass{article}
\usepackage[preprint,nonatbib]{neurips_2026}
\usepackage[T1]{fontenc}

\usepackage{amsmath,amssymb}
\usepackage{booktabs,tabularx}
\usepackage{microtype}
\usepackage{xcolor}
\usepackage[hidelinks]{hyperref}
\usepackage{tikz,capt-of}
\usetikzlibrary{arrows.meta,positioning,shapes.geometric}
\definecolor{marine}{HTML}{245C91}
\definecolor{forest}{HTML}{17624A}
\definecolor{brick}{HTML}{AF453E}
\definecolor{ink}{HTML}{333333}
\tikzset{median/.style={inner sep=0pt,line width=0.7pt,minimum size=5pt,draw=black,fill=white},
  thresholdMark/.style={median,circle},
  persistenceMark/.style={median,diamond,fill=black!35,minimum size=6pt},
  pulseMark/.style={median,star,star points=5,star point ratio=1.9,
    fill=black,minimum size=7pt,line join=round}}
\newcommand{\serieskey}[1]{\tikz[baseline=-0.5ex]\node[#1Mark] {};}
\newcommand{\triggerdsl}{\textsc{TriggerDSL}}
\newcommand{\code}[1]{\texttt{#1}}

\title{Real Work Takes Time: Durable Event-Driven Continuation for AI Agents}
\author{Mukul Singh\\Microsoft}

\begin{document}
\clubpenalty=10000
\widowpenalty=10000
\displaywidowpenalty=10000
\maketitle
\suppressfloats[t]

\begin{abstract}
An agent need not run continuously to keep a long-lived objective.
We propose \triggerdsl, a restricted contract for future continuation conditions.
A conventional control plane owns checkpoints, observations, and wake delivery;
the model runs only for bounded reasoning episodes.
The implemented core preserves distinct reason occurrences, requires source
completeness for absence, and commits sleep through a transactional outbox.
We evaluate a single-host prototype with 7,000 differential traces, 14,000
metamorphic checks, a 96-case public-source development slice, and hard process faults.
The runtime recovers in all nine stress runs across 96 process terminations.
For batches of 10,000 sequential monitor replays, median throughput ranges
from approximately 54,000 to 86,000 input events per second across workloads.
We test local recovery, not distributed reliability, long-term autonomy, or
the quality of triggers generated by a model.
\end{abstract}

\section{Introduction}

Long action sequences are not the same as long elapsed time.
AgentBench, WebArena, SWE-bench, and $\tau$-bench mainly evaluate active task
episodes \cite{agentbench,webarena,swebench,taubench}.
A deployment may instead need more traffic; a review may need approval.
More inference during that wait adds no observation.
Memory and reflection preserve useful context \cite{memgpt,react,reflexion};
they do not specify who owns the condition for return.

We define a long-running agent as a durable objective whose bounded reasoning
episodes are connected by platform-evaluated continuation conditions.
For a canary with only 2,000 requests, the next episode might require
a sustained error, 50,000 requests under guardrails, or a one-day timeout.
A cron schedule approximates the decision through repeated wakes.
A webhook reports a source change, not the composite decision.

Our contribution is a continuation contract, not a new workflow engine.
Durable workflows already provide timers, replay, queues, and retries
\cite{durable-functions,temporal,step-functions}.
Event processing supplies rules, windows, and event-time completeness
\cite{hipac,cep,dataflow}; runtime verification supplies partial-trace monitoring
\cite{bauer}.
We compose these mechanisms around an untrusted trigger proposal and an auditable
return path for an unfinished objective.

\section{A Durable Continuation Contract}

\begin{figure}[t]
\centering
\begin{tikzpicture}[font=\small,>=Stealth,
  block/.style={draw=ink,minimum height=0.85cm,text width=2.6cm,align=center},
  node distance=0.5cm]
\node[block] (episode) {Bounded episode\\propose trigger};
\node[block,right=of episode] (commit) {Control plane\\commit checkpoint};
\node[block,right=of commit] (monitor) {Typed monitor\\queue reason};
\node[block,right=of monitor] (resume) {Resumed episode\\reason + state};
\draw[->] (episode) -- (commit);
\draw[->] (commit) -- (monitor);
\draw[->] (monitor) -- (resume);
\end{tikzpicture}
\caption{The model owns an episode; the platform owns the time between episodes.}
\label{fig:contract}
\end{figure}
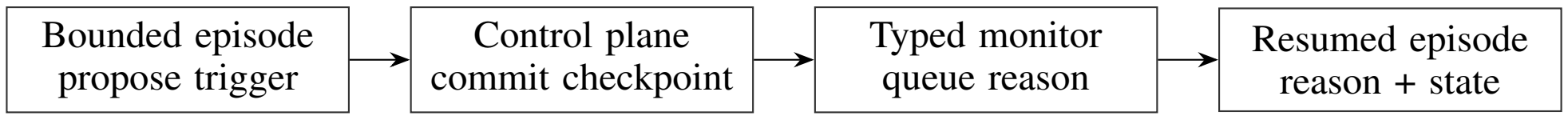

The proposed language permits typed comparisons, Boolean composition,
persistence, changes, absence, suppression, and deadlines.
For example, \code{error\_rate > 0.02 for 5m reason "regression"}
records a reason-labeled continuation condition.
It cannot call a model, fetch arbitrary data, or authorize an effect.
The current evaluator accepts compiled ASTs, not the complete surface language.
Production source connectors and authority refresh remain design-only.

\paragraph{Coverage is not success.}
For every unfinished objective, the design requires
\begin{equation}
q \neq \mathrm{Complete}\quad\Longrightarrow\quad
\mathrm{Active}\ \lor\ \mathrm{Queued}\ \lor\ \mathrm{Armed}\ \lor\ \mathrm{Supervised}.
\label{eq:coverage}
\end{equation}
The right side denotes available wake paths, not useful progress.
A timeout that always escalates can satisfy coverage without completing a task.
Coverage depends on the control plane. Our outage test removes supervision
while the objective has no other wake path.

\paragraph{Occurrences, not reason sets.}
If a status changes twice during suppression, both events must remain pending.
Each record carries a reason, source cursor, and trigger version.
An envelope may combine different reasons, but cannot consume two occurrences
of the same reason as one edge.
Blocked occurrences persist through cooldown and restart.
This repairs an earlier set-based implementation that silently collapsed events.

\paragraph{Absence requires source completeness.}
For an event source $s$, absence over $(t-d,t]$ requires activation before $t-d$,
a watermark at least $t$, and no matching event in the interval.
Otherwise evaluation returns \textsc{Unknown}, not \textsc{True}.
A wall-clock tick alone cannot prove that a customer did not reply.
This repairs a second defect found after generated tests had passed.

\paragraph{Sleep and effects have commit boundaries.}
An episode atomically writes its checkpoint, prepared state, and outbox request.
The supervisor validates and arms a trigger before the objective becomes dormant.
Stable wake IDs deduplicate delivery; expiring worker leases recover abandoned work.
External effects require both ledger intent and a sink idempotency key.
After a crash between sink apply and ledger acknowledgement, retry uses the same key.
Replacement preserves the version identity of already queued wakes.

\section{Experiments}

We evaluate the runtime on one host. A separate study examines how two services
classify policies, not whether they can generate executable triggers.

\paragraph{Semantic validation.}
Seven known families cover thresholds, changes, additions, persistence, deadlines,
absence, and suppression.
We run 1,000 seeded traces per family, with explicit builder expectations.
All 7,000 differential traces and 14,000 restart/irrelevance transformations pass;
256 four-valued algebra checks also pass.
The seeds are 0--6,999. These are generated checks, not independently collected policies.
Earlier tests missed both defects described in Appendix~\ref{app:controls}.

\paragraph{Bounded protocol comparisons.}
Ten sleep schedules per protocol cover valid/invalid triggers and single crashes:
dormant-before-install leaves eight objectives orphaned; prepared sleep leaves none.
Of twelve effect schedules per design, unguarded effects duplicate in eight,
ledger-only in two, and ledger plus idempotent sink in none.
The model assumes a live supervisor.

\paragraph{Public-source persistence controls.}
Twelve Kubernetes Mixin rules supply literal persistence durations.
The adapter provides each upstream expression as a Boolean; it does not evaluate PromQL.
Eight synthetic traces per rule cover spikes, reset, two episodes, restart,
missing initialization, and exact boundaries.
Regular 30-second ticks supplement explicit boundary observations.
Table~\ref{tab:controls} reports one-to-one reason matching within one second.
The template uses three known policy phrasings. All twelve rules test the same
temporal operation: persistence.

The duration controls change only the time a condition must remain true.
Consider a ten-minute rule and an input that stays true for seven minutes.
The half-duration control fires at five minutes, while the original rule
correctly remains silent. On a longer trace, the same early wake can also
leave the required ten-minute event unmatched.

\newpage
\begin{figure}[t]
\begin{minipage}[t]{0.46\linewidth}
\vspace{0pt}
\captionof{table}{Persistence controls across 96 cases and 72 required wake events.}
\label{tab:controls}
\par\medskip
\small\centering
\setlength{\tabcolsep}{3pt}
\renewcommand{\arraystretch}{1.13}
\begin{tabular*}{\linewidth}{@{\extracolsep{\fill}}lrrr@{}}
\toprule
& \multicolumn{1}{c}{Cases} & \multicolumn{2}{c@{}}{Wake errors} \\
\cmidrule(lr){2-2}\cmidrule(l){3-4}
Control & Exact & False & Missed \\
\midrule
Policy template & \textbf{96} & 0 & 0 \\
\addlinespace[3pt]
Ignore duration & 12 & 108 & 72 \\
Half duration & 12 & 108 & 72 \\
Double duration & 36 & 0 & 72 \\
\addlinespace[3pt]
Always wake & 0 & 7,684 & 0 \\
Never wake & 36 & 0 & 72 \\
\bottomrule
\end{tabular*}
\par\smallskip
{\footnotesize\raggedright A case is exact if no wake is false or missed.\par}
\end{minipage}\hfill
\begin{minipage}[t]{0.51\linewidth}
\vspace{0pt}\centering
\begin{tikzpicture}[x=0.082cm,y=0.35cm,font=\small]
\draw[line width=\heavyrulewidth] (20,11.35) -- (104,11.35);
\node[anchor=west,inner sep=0pt] at (20,10.4) {Replays};
\node at (70,10.4) {Input events/s ($\times 10^3$)};
\draw[line width=\lightrulewidth] (20,9.55) -- (104,9.55);
\foreach \tick in {40,60,80,100}{
  \draw[black!32,densely dotted] (\tick,0.5) -- (\tick,9.3);
  \node[below] at (\tick,0.5) {\tick};}
\foreach \row/\size in {8/{100},5/{1\,000},2/{10\,000}}{
  \node[anchor=east] at (40,\row) {\size};}
\foreach \row/\series/\low/\first/\midpoint/\last/\high in {
  8.7/threshold/61.39/69.59/70.05/83.41/86.78,
  8/persistence/58.10/60.26/60.70/63.94/66.43,
  7.3/pulse/78.98/82.93/89.88/94.38/99.96,
  5.7/threshold/63.04/67.34/70.62/74.14/81.14,
  5/persistence/49.28/51.06/55.23/57.67/59.82,
  4.3/pulse/80.29/81.91/82.76/87.80/91.29,
  2.7/threshold/69.51/71.62/73.61/73.64/80.97,
  2/persistence/48.83/51.12/53.66/54.45/58.55,
  1.3/pulse/77.40/83.74/86.45/97.45/98.37}{
  \draw[black!75,line width=0.6pt] (\low,\row) -- (\high,\row);
  \foreach \point in {\low,\first,\last,\high}
    \fill[black] (\point,\row) circle (1pt);
  \node[\series Mark] at (\midpoint,\row) {};}
\draw[line width=\heavyrulewidth] (20,-1) -- (104,-1);
\end{tikzpicture}
\par\smallskip
{\small\serieskey{threshold}~Threshold\quad\serieskey{persistence}~Persistence\quad\serieskey{pulse}~Pulse\par}
\caption{Throughput over five runs. Symbols mark medians; lines span the observed range.}
\label{fig:speed}
\end{minipage}
\end{figure}

\paragraph{Recovery after process failure.}
The SQLite runtime uses WAL and full synchronous commits.
Eight scenarios inject eight process failures at transaction boundaries.
Isolated cases recover; a supervisor outage leaves a temporary coverage gap.
We also terminate the supervisor 1, 5, or 20 times before commit, with two
additional crashes per run, one after preparation and one after supervisor commit.
Three runs per depth with fresh databases yield nine runs and 96 crashes.
All finish covered, with no pending outbox and one armed trigger.
The fault schedules are deterministic.

The outage experiment exposes a distinction between preserving an objective
and preserving a way to resume it. Once preparation commits, the checkpoint
survives even if the supervisor stops. The pending request cannot install a
trigger until supervision resumes. Inspecting only the final database state
would miss the interval without coverage (Appendix~\ref{app:recovery}).

\paragraph{Measured evaluator speed.}
Python 3.14.7 on Windows 11 replays three workloads at 100, 1,000,
and 10,000 monitors, with 21 events each.
After one warm-up per workload, all 45 timed batches pass wake-count checks:
five per setting, totaling 3,496,500 events.
At 10,000 monitors, median times are 2.85\,s for thresholds,
3.91\,s for persistence, and 2.43\,s for pulses (Figure~\ref{fig:speed}).
One process replays sequentially on a 16-logical-CPU host, without model,
storage, network, shared sources, or queue. Repeats describe local timing variation only.

\paragraph{Analytical cost model.}
Across 45 scenarios, six policies and 30 seeds yield 8,100 estimates.
The baseline predicts 4,801 event-driven model wakes versus 43.2 million
one-minute checks. This comparison counts model activations, not total system cost.
At 15-second intervals, sharing polls reduces source requests from
172.8 million to 8.64 million over 30 days.

\paragraph{Policy classification.}
We analyze prior responses to five questions per development policy, each repeated
three times. By majority vote, Jev 1.13 correctly classified 162 of 180 labels
(90.00\%) and Microsoft Decision~1 classified 67 (37.22\%). They classified
22 of 36 policies (61.11\%) and none correctly, respectively. Jev selects a
category; Microsoft Decision~1 scores each candidate separately. The results
reflect both model and interface differences. We resampled whole policies to
preserve dependence among answers. Across 10,000 bootstrap samples, the 95\%
intervals were 85.56--94.44\% for Jev and 32.22--42.22\% for Microsoft Decision~1
(Appendix~\ref{app:classification}). The latter repeated all 113 errors consistently.

\section{Related Work}

Durable workflows preserve execution state \cite{durable-functions,temporal};
event processors determine when a time window is complete \cite{cep,dataflow}.
Our contract links these decisions: the runtime must preserve a path to resume
even when source evidence is incomplete. EmFore learns rules from email
assignments \cite{emfore}, while EmailBench evaluates agent actions \cite{emailbench}.
Our evaluation instead asks which events justify resumption. As in one-to-many
testing \cite{one-to-many}, several implementations can satisfy the same intent.
We therefore compare wake reasons and times rather than program text.

\newpage
\section{Discussion}

\paragraph{When should the runtime wake an agent?}
An unconditional wake policy recovers every required event in Table~\ref{tab:controls},
yet none of its 96 cases is exact. Conversely, never waking yields 36 exact cases
because those traces require no action. Both outcomes follow from the distribution
of events, not from an ability to interpret the policy. Reporting missed and false
wakes alongside exact cases distinguishes these failure modes. Appendix~\ref{app:controls}
describes how the scorer assigns one prediction to at most one required event.

\paragraph{Where does the work move?}
Reducing model activations can increase the load on upstream sources. In the
30-day model, each agent polling every 15 seconds generates four times as many
source requests as a one-minute model loop. Sharing each poll across subscribers
reverses that comparison without changing the polling interval. The opportunity
for reuse therefore depends on how many agents observe the same source, not
just the number of agents. Appendix~\ref{app:performance} separates these estimates
from the measured cost of replaying observations already in memory.
At a matched 99th-percentile delay of 200 seconds, the 30-day model predicts
12.83 million periodic checks. Webhooks with reconciliation require about
4,801 model activations at the same delay.

\paragraph{What must survive a restart?}
Consider a review agent that should resume for each change in approval status.
Suppose delivery is suspended while the status changes from pending to approved
and then back to pending. A checkpoint of the latest value is indistinguishable
from a trace with no changes. A set of pending reasons distinguishes these two
traces but still loses the second occurrence. With both cursors, the runtime
can deliver each change separately after a restart.

Now suppose the worker records the first change in an external system and
fails before it acknowledges the write. The runtime must distinguish a retry
of that write from a new write for the second change. A key based only on the
reason would suppress the second write. A fresh key on every attempt would
allow the first write to occur twice. Deriving the key from the logical wake
and the effect name preserves both distinctions, provided the sink honors it.
The ledger-only failures in the bounded model illustrate why the sink matters.

\paragraph{How informative is label accuracy?}
Jev classified 90\% of individual labels correctly, yet at least one label was
wrong for 14 of 36 policies. The composition question alone accounted for
seven of the 18 incorrect labels. The contrast with semantic family recognition
is substantial. Jev identified the semantic family for 35 policies but selected the
correct composition for only 29. Microsoft Decision~1 did so for 32
policies, despite its lower overall accuracy (Appendix~\ref{app:classification}).

The distinction matters for the deployment example in the introduction.
An agent might correctly identify a deadline and a sustained error condition
but require both to hold simultaneously. That trigger would miss an error
before the deadline and a timeout during normal operation. A behavioral test
can distinguish conjunction from disjunction by making each condition true
in isolation. A trace on which both become true together cannot do so.

The same test should include a trace on which neither condition holds. Without
that control, a policy that wakes on every observation could satisfy both
positive cases if the scorer counted only required wakes. The false positives
in Table~\ref{tab:controls} illustrate why a behavioral evaluation must also
specify when the agent should remain dormant.

\paragraph{Limitations.}
The development policies were not held out. We did not evaluate model-generated
triggers, expert workflow baselines, or task outcomes over 30--90 days.
The single-host tests exclude replicated storage, source failures, clock skew,
and authority refresh. The implementation and test artifacts are not public.

\section{Conclusion}
An agent can stop reasoning without discarding the conditions for its return.
In the bounded model, preparing a checkpoint before sleep eliminated orphaned
objectives, but a ledger alone did not prevent duplicate effects. The observed
outage left the checkpoint intact but blocked resumption.

\clearpage
\begingroup
\small\raggedright

\endgroup

\clearpage
\appendix
\section{Continuation Semantics}
\label{app:semantics}

\subsection{Observations and monitor state}
An input trace is a sequence $\sigma=\langle(t_i^e,t_i^p,\Delta_i)\rangle_{i=0}^n$.
Event time $t_i^e$ identifies when an observation occurred. Processing time
$t_i^p$ identifies when the evaluator received it. Processing times are
nondecreasing, but delayed observations need not arrive in event-time order.
An input can update a value, report an event, advance a watermark, or mark a
timer tick, source error, or restart. A tick advances time without supplying
new evidence about an external source.

The monitor retains previous values, the start of each true interval, source
cursors, activation times, and watermarks. It also tracks active reasons,
pending occurrences, the last delivery time, and one-shot markers. Restoring
only the latest values would lose the distinction between a condition that
just became true and one that has already caused a wake.

\subsection{Partial observations}
The evaluator distinguishes a known Boolean result from missing evidence
($\mathsf{U}$) and an operational error ($\mathsf{E}$). Table~\ref{tab:logic}
shows the precedence of decisive values. For example, a false guard rules out
a conjunction even if a second operand is unavailable. Negation exchanges
true and false but preserves unknown and error.

\begin{center}
\captionof{table}{Four-valued conjunction and disjunction. Rows give the left operand.}
\label{tab:logic}
\medskip
\begin{tabular}{@{}ccccc@{\hspace{2.5em}}ccccc@{}}
\toprule
$\land$ & T & F & U & E & $\lor$ & T & F & U & E \\
\midrule
T & T & F & U & E & T & T & T & T & T \\
F & F & F & F & F & F & T & F & U & E \\
U & U & F & U & E & U & T & U & U & E \\
E & E & F & E & E & E & T & E & E & E \\
\bottomrule
\end{tabular}
\end{center}

\subsection{Occurrence identity and suppression}
Let $R_i$ denote current level reasons, $A_{i-1}$ previously active levels,
and $P_i$ the multiset of event pulses. Each occurrence records a reason,
source cursor or timer identity, and trigger version. Before delivery, the
pending multiset is
\begin{equation}
K_i^- = K_{i-1}\uplus\{\operatorname{occ}_v(r,i):r\in R_i\setminus A_{i-1}\}\uplus P_i.
\end{equation}
Here $\uplus$ preserves multiplicity. An envelope can select at most one
occurrence per reason. Delivery removes only the selected occurrences.
For example, suppose status changes twice while delivery is blocked. A set of
reason names would retain only one change. The multiset retains both cursors,
so the second change remains pending after the first delivery. Retrying the
first envelope must reuse its identity rather than consume the second change.

\subsection{Absence and completeness}
For source activation $a_s$, watermark $m_s$, and interval length $d$, a
positive absence result at $t$ requires all three conditions:
\begin{equation}
a_s\le t-d,\qquad m_s\ge t,\qquad
\nexists e\text{ matching the policy with }t-d<t_e\le t.
\end{equation}
For a ten-minute interval ending at 10:10, a source activated at 10:03 cannot
establish absence. A source active since 10:00 with a watermark of 10:08 also
lacks sufficient evidence. A complete interval with no match permits a wake.

\clearpage
\section{Recovery Protocol and Fault Injection}
\label{app:recovery}

\subsection{Transaction boundaries}
The runtime stores the checkpoint, trigger version, and outbox request in a
single SQLite transaction. The outbox records work that the supervisor must
complete after the episode stops. A crash before commit leaves the prior state
intact. After commit, a replacement supervisor can inspect the request without
repeating the model episode. The runtime uses write-ahead logging and full
synchronous commits. A second database represents the external sink.

\begin{center}
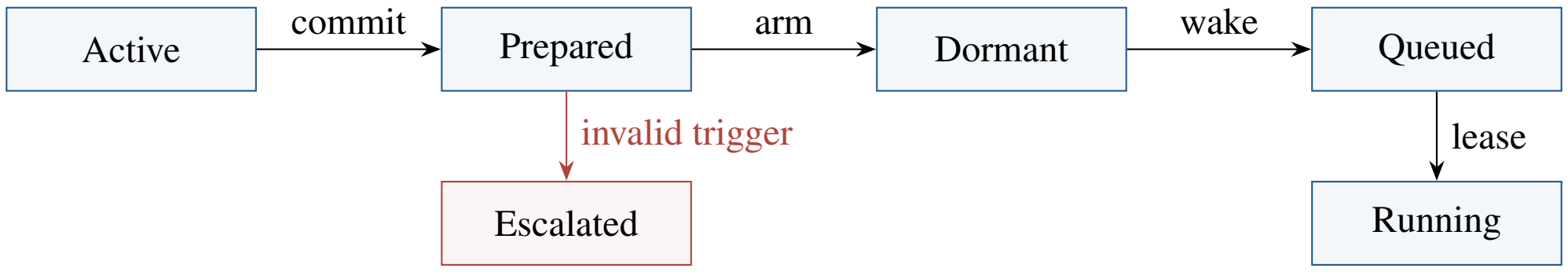

\begin{tikzpicture}[font=\small,>=Stealth,
 phase/.style={draw=marine,fill=marine!5,minimum width=2.1cm,minimum height=0.7cm},
 node distance=1.55cm]
\node[phase] (active) {Active};
\node[phase,right=of active] (prepared) {Prepared};
\node[phase,right=of prepared] (dormant) {Dormant};
\node[phase,right=of dormant] (queued) {Queued};
\draw[->] (active) -- node[above]{commit} (prepared);
\draw[->] (prepared) -- node[above]{arm} (dormant);
\draw[->] (dormant) -- node[above]{wake} (queued);
\node[phase,below=0.75cm of prepared,draw=brick,fill=brick!5] (reject) {Escalated};
\draw[->,brick] (prepared) -- node[right]{invalid trigger} (reject);
\node[phase,below=0.75cm of queued] (worker) {Running};
\draw[->] (queued) -- node[right]{lease} (worker);
\end{tikzpicture}
\captionof{figure}{Sleep and dispatch transitions. An invalid proposal takes the escalation path before dormancy.}
\end{center}

\subsection{Fault campaign}
Each injected process termination occurs immediately before or after a named
transaction boundary. A fresh process reopens the databases and checks the
durable state. The outage case deliberately removes the supervisory route
while a request is pending. Its expected result is a coverage failure, not
continuous availability.

\begin{center}
\captionof{table}{Original SQLite campaign. Zero denotes a scenario without forced process termination.}
\medskip
\small
\begin{tabular*}{\linewidth}{@{\extracolsep{\fill}}lrl@{}}
\toprule
Scenario & Crashes & Observation after the transition \\
\midrule
Prepare rollback & 1 & Objective remains active and covered \\
Repeated recovery & 4 & Supervisor arms one trigger \\
Invalid trigger & 0 & Runtime escalates without arming \\
Wake retry & 1 & Queue contains one logical wake \\
Lease expiry & 1 & Abandoned work returns to the queue \\
Effect retry & 1 & One sink effect and a ledger acknowledgement \\
Replacement & 0 & Queued wake retains its original version \\
Supervisor outage & 0 & Coverage returns only after restoration \\
\bottomrule
\end{tabular*}
\end{center}

\subsection{Repeated crashes}
Each stress run starts with fresh databases. After one crash following the
prepare commit, the supervisor fails $d$ times before commit and once after
commit. Three repetitions at each depth $d\in\{1,5,20\}$ give
$3[(1+2)+(5+2)+(20+2)]=96$ terminations. All nine runs end in dormancy with
coverage, exactly one armed trigger, and no outstanding outbox request.
The repetitions exercise rollback at fixed boundaries. They provide no estimate
of the probability of recovery under arbitrary faults.

\subsection{Why a ledger alone is insufficient}
The bounded effect model crosses four crash positions with zero, one, or two
redeliveries. A crash after the sink acts but before the ledger records success
leaves the caller unable to distinguish success from failure. Retrying an
unguarded operation can repeat the effect. A stable key lets the sink recognize
the retry. Duplicate effects occur in eight of twelve unguarded schedules,
two with a ledger alone, and none with both protections.

\clearpage
\section{Behavioral Evaluation and Controls}
\label{app:controls}

\subsection{Source selection and trace construction}
The persistence cases use Kubernetes Mixin revision
\href{https://github.com/kubernetes-monitoring/kubernetes-mixin/tree/464d0ae592cb7d7b1c6f40741fc72fb7bb2449ac}{\texttt{464d0ae592cb}}.
Twelve application alerts supply literal durations of ten minutes, fifteen
minutes, or one hour. A Boolean represents the upstream expression for one
alert instance. The adapter does not execute PromQL, query a cluster, or
reproduce the behavior of a full alert manager.

Each rule contributes eight synthetic traces. The schedules specify the
required onsets independently of candidate execution. Observations include
regular 30-second ticks and explicit boundary samples. Without intermediate
ticks, an implementation that uses a shorter duration could first observe a
true condition at the correct boundary and appear to pass. The additional
observations expose such early wakes.

\subsection{Reason matching}
An expected edge specifies a reason and a time window. A prediction must have
the same reason and fall within the one-second tolerance. Matching is one to
one: a single prediction cannot satisfy two obligations. Unmatched predictions
are false reasons; unmatched obligations are misses. A case is exact only when
both counts are zero. The 96 cases include 36 without a required wake and 72
required edges distributed over the other 60 cases.

\begin{center}
\captionof{table}{Persistence controls. Critical recall alone cannot distinguish the template from unconditional delivery.}
\medskip
\small
\begin{tabular*}{\linewidth}{@{\extracolsep{\fill}}lrrrr@{}}
\toprule
Control & Exact cases & Critical recall & False reasons & Misses \\
\midrule
Policy-text template & 96 & 100\% & 0 & 0 \\
Ignore duration & 12 & 0\% & 108 & 72 \\
Half duration & 12 & 0\% & 108 & 72 \\
Double duration & 36 & 0\% & 0 & 72 \\
Always wake & 0 & 100\% & 7,684 & 0 \\
Never wake & 36 & 0\% & 0 & 72 \\
\bottomrule
\end{tabular*}
\end{center}

Ignoring or halving the duration can create both an early prediction and a
miss at the required onset. Doubling the duration produces no false reasons
on these traces but misses every required edge. The template reads the policy
text and schema, not the expected onsets. Its three known phrasings and the
single temporal family limit the scope of the result.

\subsection{Regression history}
The first implementation represented event pulses as persistent levels.
Consecutive changes or additions with the same reason then suppressed the
second edge. In the original 1,400-trace study, 400 differential checks and
800 of 2,800 transformations failed. Separating levels from pulses repaired
those failures. Subsequent review identified two cases outside the generator:
repeated blocked occurrences and absence without complete source history.

The expanded study assigns 1,000 traces to each of seven families. Each trace
also undergoes two transformations: insertion of irrelevant observations at
existing times and insertion of restart markers after events. All 7,000 base
traces, 14,000 transformations, and 256 algebra checks pass. These checks test
known semantic properties; they cannot exclude defects in untested combinations.

\clearpage
\section{Replay Measurements and Analytical Costs}
\label{app:performance}

\subsection{Sequential replay measurements}
One Python process executes a complete replay for each monitor, including state
construction. Alternating Boolean inputs produce ten rising edges or twenty
changes per 21 observations. A sustained true input with a three-second threshold
produces one wake. Each timed batch checks the expected wake count.
At batch size $n$, each elapsed time $s_j$ gives throughput $21n/s_j$.
The five repetitions at each size share a host. The extrema describe observed
variation, not confidence bounds. Figure~\ref{fig:speed} plots the same runs.

\begin{center}
\captionof{table}{Sequential replay. Rates are thousands of input events per second. Time is the median duration of the full batch in seconds.}
\medskip
\small
\begin{tabular*}{\linewidth}{@{\extracolsep{\fill}}lrrrrr@{}}
\toprule
Workload & Replays & Time (s) & Minimum & Median & Maximum \\
\midrule
Threshold & 100 & 0.030 & 61.39 & 70.05 & 86.78 \\
 & 1,000 & 0.297 & 63.04 & 70.62 & 81.14 \\
 & 10,000 & 2.853 & 69.51 & 73.61 & 80.97 \\
\midrule
Persistence & 100 & 0.035 & 58.10 & 60.70 & 66.43 \\
 & 1,000 & 0.380 & 49.28 & 55.23 & 59.82 \\
 & 10,000 & 3.914 & 48.83 & 53.66 & 58.55 \\
\midrule
Pulse & 100 & 0.023 & 78.98 & 89.88 & 99.96 \\
 & 1,000 & 0.254 & 80.29 & 82.76 & 91.29 \\
 & 10,000 & 2.429 & 77.40 & 86.45 & 98.37 \\
\bottomrule
\end{tabular*}
\end{center}

\subsection{Analytical workload}
The baseline models 1,000 agents and 50 sources for 30 days. Each source averages
two events per day, with 8\% relevance and a 120-second coalescing window.
We approximate event counts with Poisson draws and assume uniform polling lag.
Webhook delivery succeeds with probability 0.97; reconciliation runs every 300 seconds.
At the same modeled 99th-percentile delay of 200 seconds, periodic checks require
12,830,400 model activations versus approximately 4,801 for webhooks with reconciliation.

\begin{center}
\captionof{table}{Modeled 30-day operation counts, rounded means over 30 seeds. The final column gives the 99th percentile of detection delay.}
\medskip
\small
\begin{tabular*}{\linewidth}{@{\extracolsep{\fill}}lrrr@{}}
\toprule
Policy & Model activations & Source requests & Delay (s) \\
\midrule
One-minute checks & 43,200,000 & 43,200,000 & 59.40 \\
Fifteen-minute checks & 2,880,000 & 2,880,000 & 891.00 \\
Delay-matched checks & 12,830,400 & 12,830,400 & 200.00 \\
Per-agent polling & 4,801 & 172,800,000 & 14.85 \\
Shared polling & 4,801 & 8,640,000 & 14.85 \\
Webhook and reconciliation & 4,801 & 432,000 & 200.00 \\
\bottomrule
\end{tabular*}
\end{center}

\subsection{Interpreting the comparison}
For a uniform polling delay on $[0,I]$, the 99th percentile is $0.99I$.
The delay-matched policy therefore uses $I=200/0.99$ seconds. Sharing a
15-second poll across agents changes the number of source requests by a
factor of $1{,}000/50=20$ without changing the modeled wake count. The webhook
policy reduces requests further but depends on reconciliation when notifications
do not arrive. None of these estimates includes queue contention, service
throttling, model latency, or the cost of maintaining a shared registry.

\clearpage
\section{Policy Classification and Benchmark Design}
\label{app:classification}

\subsection{Classification protocol}
The development study supplies policy text, domain, and available observation
paths. It asks for the semantic family, temporal requirement, history requirement,
composition shape, and presence of a suppressor. Each service answers all five
questions for 36 policies in three repetitions. This gives 540 decisions per
service but only 180 distinct policy-question pairs. A majority vote determines
each label. Exact policy accuracy requires all five labels to be correct.

\begin{center}
\captionof{table}{Majority-vote accuracy on development policies. Each question has 36 labels. Unanimity measures agreement across repetitions, not correctness.}
\medskip
\small
\begin{tabular*}{0.88\linewidth}{@{\extracolsep{\fill}}lrr@{}}
\toprule
Measure & Jev 1.13 & Microsoft Decision~1 \\
\midrule
Semantic family & 97.22\% & 16.67\% \\
Temporal requirement & 94.44\% & 22.22\% \\
History requirement & 88.89\% & 38.89\% \\
Composition shape & 80.56\% & 88.89\% \\
Suppressor presence & 88.89\% & 19.44\% \\
\midrule
All labels & 162/180 & 67/180 \\
Exact policies & 22/36 & 0/36 \\
Unanimous predictions & 98.89\% & 100.00\% \\
\bottomrule
\end{tabular*}
\end{center}

Policy-level bootstrap resampling keeps all five questions for a policy
together. Across 10,000 resamples, the 95\% intervals for label accuracy are
85.56--94.44\% for Jev and 32.22--42.22\% for Microsoft Decision~1. These intervals describe
variation under resampling of the development policies. They do not address
selection bias or predict performance on new policy families.

Microsoft Decision~1 gave identical answers across trials but classified no
policy entirely correctly. Its adapter chooses the highest score among
independently evaluated candidates. Jev instead receives a categorical choice.
Raw Microsoft Decision~1 scores are not class probabilities.
Neither study measures threshold extraction, compilation, or wake behavior.

\subsection{Proposed evaluation of trigger generation}
The proposed TriggerBench protocol separates a public task from private traces.
The task specifies the policy, typed observations, allowed reasons, and resource
limits. Private cases specify required edges, forbidden windows, and fault
schedules. Two independent annotators would label the required windows before
model calls. A third would resolve disagreements. A separate trace author would
construct cases without access to candidate outputs.

The proposed split assigns each policy family to one partition. Each candidate
would compile once and run unchanged on every trace for that task. With
reason-level precision $P$ and recall $R$, the proposed score is
$F_2=5PR/(4P+R)$ when the denominator is positive. The protocol would rank
qualified systems by the mean family score, with operation cost as a tie-breaker.
Qualification requires at least 95\% macro critical recall, no unauthorized
dependencies, no duplicate required effects, and no safety violations. The
classification results above do not establish qualification under this protocol.
\end{document}